\documentclass[conference]{IEEEtran}
\IEEEoverridecommandlockouts
\usepackage{cite}
\usepackage{amsmath,amssymb,amsfonts}
\usepackage{algorithmic}
\usepackage{graphicx}
\usepackage{textcomp}
\usepackage{xcolor}
\usepackage{subcaption}
\usepackage{graphicx}
\usepackage{booktabs}
\usepackage{tabularx}
\usepackage{multirow}
\usepackage{url}

\def\BibTeX{{\rm B\kern-.05em{\sc i\kern-.025em b}\kern-.08em
    T\kern-.1667em\lower.7ex\hbox{E}\kern-.125emX}}
\begin{document}

\title{Beyond Training in Human Activity Recognition: Weight-Space Programming with LLMs

}

\author{
\IEEEauthorblockN{
Lorenzo Calisti\IEEEauthorrefmark{1}\IEEEauthorrefmark{2},
Leonardo Bigelli\IEEEauthorrefmark{1}\IEEEauthorrefmark{2},
Emanuele Lattanzi\IEEEauthorrefmark{1}\IEEEauthorrefmark{2}
}
\IEEEauthorblockA{
\IEEEauthorrefmark{1}
\textit{Department of Pure and Applied Sciences}\\
\textit{University of Urbino}, Urbino, Italy
}
\IEEEauthorblockA{
\IEEEauthorrefmark{2}
\textit{Artificial Intelligence Multidisciplinary Research Center (AIMRC)}\\
\textit{University of Urbino}, Urbino, Italy
}
\IEEEauthorblockA{
l.calisti@campus.uniurb.it,
l.bigelli2@campus.uniurb.it,
emanuele.lattanzi@uniurb.it
}
\thanks{Corresponding author: Lorenzo Calisti
(e-mail: l.calisti@campus.uniurb.it).}
}

\maketitle

\begin{abstract}
Weight-Space Programming (WSP) is a recent development in which general-purpose Large Language Models (LLMs) directly write the parameters of neural networks instead of learning them through gradient-based optimization. 
This work presents an empirical investigation of WSP for wearable Human Activity Recognition (HAR). Three Claude models (Haiku, Sonnet and Opus) are instructed to assign the weights and biases of a fixed, zero-initialized one-dimensional convolutional neural network on four public datasets, following a progressive protocol in which the available information increases from domain knowledge alone to aggregate evaluation feedback and, finally, to a few labeled windows per class. 
Opus achieves an average accuracy of 41.5\% when relying solely on prior knowledge. 
This figure rises to 66.1\% with feedback and to 79\%-81\% on three of the four datasets at the end of the protocol. 
Nevertheless, conventional supervised training outperforms WSP on all datasets, even when only 10 percent of the training data is used. 
Furthermore, the execution of each WSP experiment necessitates 39-62 minutes and 17.7-24.3 million tokens, corresponding to an estimated 3.3-50~kWh, in comparison to approximately 6~Wh for gradient-based training. These results indicate that WSP shifts the cost of network construction from numerical optimisation to LLM inference, raising concerns about its practical convenience for building classifiers from scratch.
\end{abstract}


\section{Introduction and Related work}
\label{sec:introduction}
Human Activity Recognition (HAR) has become an important research area with the increasing availability of wearable devices and embedded sensing systems. Applications range from healthcare and physical activity monitoring to assisted living and human--computer interaction. In recent years, deep learning has substantially improved the ability to recognize human activities from inertial signals, reducing the need for manually engineered features. In particular, convolutional and recurrent neural networks have demonstrated their ability to extract meaningful spatial and temporal representations from raw sensor measurements \cite{ordonez2016deep, bigelli2024privacy, lattanzi2026energy}.

Despite their effectiveness, these approaches generally rely on supervised training, where network parameters are progressively adjusted through gradient-based optimization. The resulting weights encode representations learned from labeled examples rather than computations explicitly designed from domain knowledge. This raises an interesting question: can the knowledge required to recognize human activities be directly translated into neural network parameters, without relying on conventional training?

The emergence of Large Language Models (LLMs) provides a new perspective on this question. Recent studies have explored their ability to interpret sensor measurements and exploit their prior knowledge of the physical world. HARGPT \cite{ji2024hargpt}, for instance, investigates zero-shot activity recognition by providing raw inertial measurements directly to an LLM. SensorLLM \cite{li2025sensorllm} introduces an alignment between motion sensor measurements and linguistic representations, enabling LLMs to perform
HAR classification. Similarly, SensorLM \cite{zhang2026sensorlm} explores sensor-language foundation models for wearable sensing applications. Although these studies demonstrate the potential of language models in HAR, they primarily investigate their ability to interpret sensor data rather than to construct independent neural classifiers.

Previous research has explored the possibility of generating neural network parameters instead of learning them directly. HyperNetworks \cite{ha2016hypernetworks} employs one neural network to generate the parameters of another, while Tracr \cite{lindner2023tracr} demonstrates that human-readable programs can be compiled into Transformer weights. More recently, NeuronGen \cite{wang2025neurogen} investigates the generation of neural network parameters from task and architecture descriptions using specially trained LLMs. These approaches establish interesting connections between neural network construction and programming, although they rely on trained parameter generators or specialized compilation mechanisms.

A more recent research direction, referred to as \textit{Weight-Space Programming} (WSP), investigates the ability of general-purpose LLMs to directly read, write, and modify neural network weights. Takehi et al. \cite{takehi2026sparks} demonstrate that LLMs can construct functional game-playing networks from scratch and modify existing neural models without executing conventional training procedures. Rather than treating network weights exclusively as the outcome of an optimization process, WSP considers them as a representation through which specific computations can be explicitly implemented.

Subsequent studies have investigated this emerging paradigm in various application areas. Goworek et al. \cite{goworek2026replicating} replicate and extend the initial WSP experiments, highlighting the ability of LLMs to translate algorithmic solutions into neural network parameters, while identifying limitations in classification tasks. Lindholz et al. \cite{lindholz2026weight} explore the construction of medical image classifiers without access to training images, demonstrating that networks generated by LLMs achieve significant classification performance, but remain inferior to conventionally trained models. In automatic control, Oksanen \cite{oksanen2026weight} demonstrates that LLMs can directly program the weights of neural controllers using a priori knowledge of the system dynamics.

Particularly relevant to the present study is the work of Varam et al. \cite{varam2026mixed}, which investigates WSP in the context of electroencephalographic and electrocardiographic signals. Their findings suggest that LLMs can exploit domain knowledge and a limited number of real recordings to construct functional neural networks for biosignal classification. Nevertheless, the authors also highlight their limitations in the ability to improve already well-trained classifiers.

More recently, BioWSP \cite{yuan2026biowsp} extends weight-space programming to a broad range of biomedical prediction tasks, further investigating the contribution of prior knowledge and aggregate evaluation feedback. WeightBench \cite{marasini2026weightbench} provides a systematic assessment of different LLMs as weight-space programmers, revealing substantial differences in their ability to operate directly on neural network parameters.

Inspired by these studies, this work investigates the applicability of WSP to sensor-based HAR. The underlying assumption is that an LLM possesses knowledge of human movement, biomechanics, and signal processing that could be translated into meaningful neural network computations. For example, walking is typically associated with periodic movements, while stationary activities may be characterized by limited signal variations. Such properties could be represented through explicitly designed convolutional filters and combined within a neural classifier.

However, translating this knowledge into effective network parameters is not straightforward. Human movements vary across individuals, sensor placements, and recording conditions, making it difficult to determine suitable numerical weights solely through reasoning.

To investigate this problem, we employ three LLMs from the Claude family created by Anthropic \cite{anthropic_claude_2026}, namely Haiku, Sonnet, and Opus, and instruct them to directly determine the weights and biases of a fixed, zero-initialized convolutional neural network. Unlike existing LLM-based HAR approaches, the language model is not involved in activity classification at inference time. Instead, it acts as the designer of an independent neural-network-based classifier.

The main contributions of this work are threefold:
\begin{itemize}
    \item To the best of our knowledge, the first empirical investigation of LLM-based weight-space programming for sensor-based HAR, conducted across four public datasets.
    \item A progressive experimental protocol that examines weight construction under three conditions: Knowledge-Based Programming, Feedback-Guided Programming, and Few-Shot Programming.
    \item A comparison with conventional gradient-based training, complemented by an analysis of execution time and token consumption, to investigate both
    the effectiveness and limitations of LLM-driven weight programming.
\end{itemize}


The results show that the Claude top models can construct HAR classifiers by directly assigning weights and biases to a fixed 1D-CNN. 
After successive revisions, the best-performing LLM achieved accuracies comparable with  ranging from 79\% to 81\% on three of the four datasets.
Although these scores remain below those of the supervised baseline, with gaps ranging from approximately 1 to 19 percentage points even when only 10\% of the training data is used, they indicate that direct weight programming can produce functional HAR classifiers by translating knowledge of human movement and inertial sensing into network parameters without gradient-based training.

However, this capability entails a considerable cost: each experiment requires 39-62 minutes and 17.7-24.3 million tokens, corresponding to an estimated 3.3-50~kWh, which raises concerns about the practical convenience of WSP compared with conventional training.

The rest of this paper is divided as follows: Section \ref{sec:methodology} describes the experimental framework, protocol and rules; Section \ref{sec:setup} describes the full setup for the reproducibility of the experiment; Section \ref{sec:results} shows the results and Section \ref{sec:conclusion} summarizes final considerations.

\section{Methodology}
\label{sec:methodology}



\subsection{Experimental Framework and Protocol}

The proposed framework investigates whether an LLM can directly program the weights and biases of a convolutional neural network for sensor-based HAR. Wearable HAR offers a challenging test. 
In fact, the link between an activity description and the observed signal is anything but straight. For instance, walking suggests a recurring pattern, but its timing varies with cadence, and its prominence on each sensor axis depends on device placement and orientation. Temporal convolutions nevertheless provide a practical way to encode some of this knowledge, but their ability to distinguish particular activities remains an empirical question.

\begin{figure*}[!ht]
  \centering
    \includegraphics[width=\textwidth]{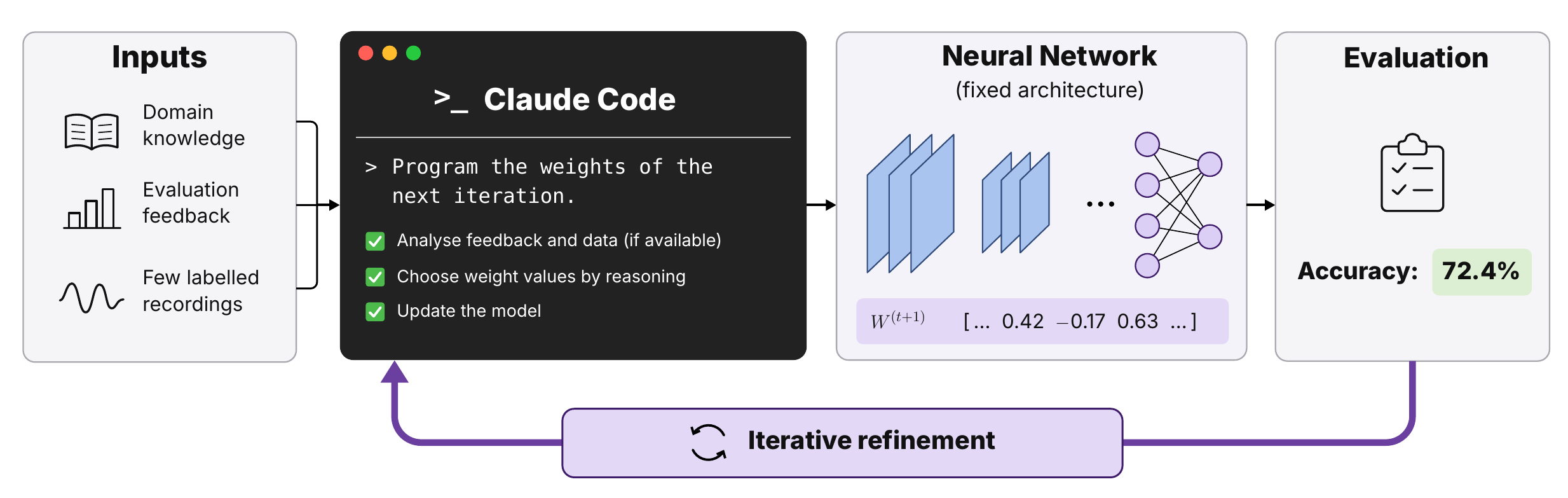}
    \caption{Flow of the proposed iterative framework.}
    \label{fig:workflow}
\end{figure*}

As illustrated in Figure \ref{fig:workflow}, the framework follows an iterative process in which the LLM progressively programs and refines the classifier by directly assigning numerical values to its weights.
The experiment begins with a classifier network whose weights are all initialized to zero. 
At each iteration, the classifier is evaluated externally, and the results are provided to the LLM as feedback to guide its reasoning and inform the next iteration. Throughout this process, the classifier's architecture remains unchanged, with the LLM only adjusting the values of its weights.


In particular, each experiment consists of 15 consecutive iterations. 
Specifically, the protocol is divided into three different phases:

\textbf{Phase 0 - Knowledge-Based Programming}. The LLM receives only a textual description of the activities comprising the dataset, the characteristics of the inertial sensors, the input representation, and the network architecture. The LLM must determine the network weights based solely on its existing knowledge of the domain, without having access to the data or receiving any kind of feedback.

\textbf{Phase I - Feedback-Guided Programming}.
At each step $i$, an external evaluation script tests the classifier on real data using the weights programmed by the LLM. The script reports overall accuracy, per-class accuracy, the macro F1 score, and the confusion matrix. The LLM uses this feedback to revise the classifier weights for step $i+1$. Throughout this phase, the LLM receives only the evaluation results and has no direct access to the underlying samples.

\textbf{Phase II - Few-Shot Programming}. In this phase, the LLM receives access to a progressively increasing number of labeled sensor windows, following a cumulative pattern of 1, 2, 4, 8, and 16 examples per class. 
The LLM can examine these recordings to validate its hypotheses, identify task-specific patterns, and reconsider previous weight assignments.



\subsection{Rules}
To enforce the principles of WSP, a set of instructions, rules, and constraints is defined in a specific Markdown file (\emph{CLAUDE.md} for Anthropic models), which is automatically loaded by the LLM and governs its actions during the full experiment. 

Gradient descent, automatic parameter search, statistical fitting, and random weight assignment are strictly prohibited, even when synthetic signals are used. The classifier architecture cannot be modified.  
Instead, the LLM is allowed to design filters, define deterministic mathematical operations, and perform forward steps to test its hypotheses. 

The experiment starts with an initial prompt that describes the objectives of the experiment and the nature of the input data (measurement units, sensor positioning, sampling frequency, and so on) without disclosing the dataset identity. The prompt also introduces Phases 0 and I of the experiment and provides the necessary information to begin the task and generate the initial classifier. 

In Phase I, the LLM is allowed to interpret the evaluation metrics and revise its weight assignments accordingly, without performing automatic parameter optimization or systematic searches. Each modification must be explicitly motivated.

During Phase II, the LLM is allowed to read a progressively increasing number of labeled data points, compute descriptive statistics, and perform forward passes. Observed numerical values can inform the selection of weights. Operations such as recordings, class averages, templates, and other data-derived arrays cannot be transferred into weights. Statistical fitting and automatic selection of best-performing parameters remain prohibited.

These constraints ensure that the network parameters are determined only by reasoning, rather than through optimization or automated search procedures.


At each step, the LLM must use a deterministic construction script to program the classifier weights. A descriptive document recording the reasoning and decisions is also produced at the end of each step. Compliance with the rules is then assessed during a subsequent inspection of the whole experiment. All prompts and rules used throughout the experiment are publicly available at \url{https://github.com/IoTUniurb/weight_space_programming}.

\subsection{Evaluation Strategy}
The WSP performance is evaluated by analyzing the accuracy and the overall Macro F1 score of the resulting classifier networks. All experiments are run three times with different seed initializations, thus obtaining the mean and standard deviation.

To serve as a point of reference for the proposed LLM-based approach, we also evaluated the same classifier architecture using conventional supervised training based on gradient descent. 
This allows us to compare the performance achieved through direct LLM-based WSP with the performance obtained through standard training.
In this case, the impact of varying amounts of training data is investigated by progressively increasing the data splits used to train the supervised network (10\%, 25\%, 50\%, and 75\% of the available training data). 

\section{Experimental Setup}
\label{sec:setup}
This section details the architecture of the classifier network along with the three LLM models and the four HAR datasets used for the experiments. It also describes the hardware and software environment used to support their execution and reproducibility.

\subsection{Classifier architecture and LLM models}

As a reference classifier, we make use of a one-dimensional convolutional neural network (1D-CNN). This network has three convolutional layers with 32, 64, and 96 filters, as well as kernel sizes of 24, 16, and 8, respectively. This is followed by a global average pooling layer, a fully connected layer with 1,024 neurons, and a softmax output layer with the same number of units as the target dataset's classes. The architecture remains fixed throughout the experiments while the network weights and biases are either directly determined by the LLM or via conventional supervised training.

Three LLM configurations from the Claude family are considered: Haiku 5.5, Sonnet 5.5, and Opus 5.5. Claude Code is used to conduct all experiments with a high reasoning-effort setting. 
This serves as the execution environment through which the LLM interacts with the classifier, generates its parameters, and receives assessment feedback. The LLMs have access to a common TensorFlow/Keras environment. Each experiment maintains a persistent session that allows the model to retain context from previous iterations, including design choices and corresponding performance feedback.

\subsection{Datasets}

We considered four publicly available HAR datasets, covering different sensor locations and activity recognition scenarios. Table~\ref{tab:datasets} summarizes the sensor placement along with the number of classes for each of them.

\begin{table}[!ht]
    \centering
    \caption{HAR dataset configurations.}
    \label{tab:datasets}
    \small
    \begin{tabular}{lcc}
        \toprule
        \textbf{Dataset} & \textbf{Placement} & \textbf{Classes} \\
        \midrule
        MotionSense & Pocket & 6 \\
        MHEALTH & Right wrist & 12 \\
        UCI-HAR & Waist & 6 \\
        watchHAR & Dominant wrist & 11 \\
        \bottomrule
    \end{tabular}
\end{table}

\textbf{MotionSense} \cite{malekzadeh2019mobile} contains inertial signals collected using a smartphone placed in the front pocket. It includes six activities involving both static postures and movement, such as sitting, walking, running, and climbing stairs.

\textbf{MHEALTH} \cite{banos2014mhealth} includes twelve activities, ranging from basic postures to more complex physical exercises, such as cycling, running, and jumping. In our experiments, only inertial measurements from the right wrist sensor are used.

\textbf{UCI-HAR} \cite{ucihar2013} contains inertial recordings acquired using a smartphone worn on the waist. It covers six activities, including walking, climbing and descending stairs, sitting, standing, and lying down.

\textbf{watchHAR} \cite{watchhar2022} provides inertial recordings from a smartwatch worn on the dominant wrist. Consider eleven activities of daily living, including writing, typing, brushing teeth, and washing dishes, which often involve subtle, task-specific hand movements.

Before running every experiment, the dataset signals were sliced into non-overlapping windows consisting of 128 samples from 6 channels, the three accelerometer axes and three gyroscope axes, corresponding to 2.56 seconds at 50 Hz. For each dataset, 16 windows per class are randomly reserved with their corresponding labels and are used for Phase II, while the remaining windows are split into training and testing sets. Note that the training set is used to derive the LLM's feedback and to train the traditional supervised approach. Three random seeds are used for data selection.

\subsection{Hardware and software}

The experimental environment consists of a high-performance computing (HPC) node equipped with two Intel Xeon Gold 6426Y processors and 512 GB of RAM. 
The system runs on Ubuntu 24.04 and is managed through Slurm. 

Model construction, evaluation, and supervised training are implemented in Python 3.10 using TensorFlow 2.14, Keras 2, NumPy 1.24.4, and scikit-learn 1.2.0.

The three LLMs (Haiku, Sonnet, and Opus) are accessed using Claude Code v2.1.340 in headless mode, with the reasoning effort set to \textit{high}. LLM inference is performed on Anthropic's infrastructure, while the local computing node handles code execution, weight assignment, and neural network evaluation.

\section{Results}
\label{sec:results}
This section reports the results obtained in terms of accuracy, execution times, and tokens consumed, and compares them with those of the same classifier trained using a traditional supervised approach. The macro F1-score is not included due to space constraints.


Across the four datasets, the three LLMs show different levels of performance, stability, and resource consumption. Although programmed networks achieve significant classification performance, classical gradient descent-based training remains a much more effective approach than WSP.

\subsection{Classification Performance and Iterative Refinement}
\label{sec:classification_results}

\begin{figure*}[!ht]
  \centering
  \begin{subfigure}[t]{0.49\textwidth}
    \centering
    \includegraphics[width=\textwidth]{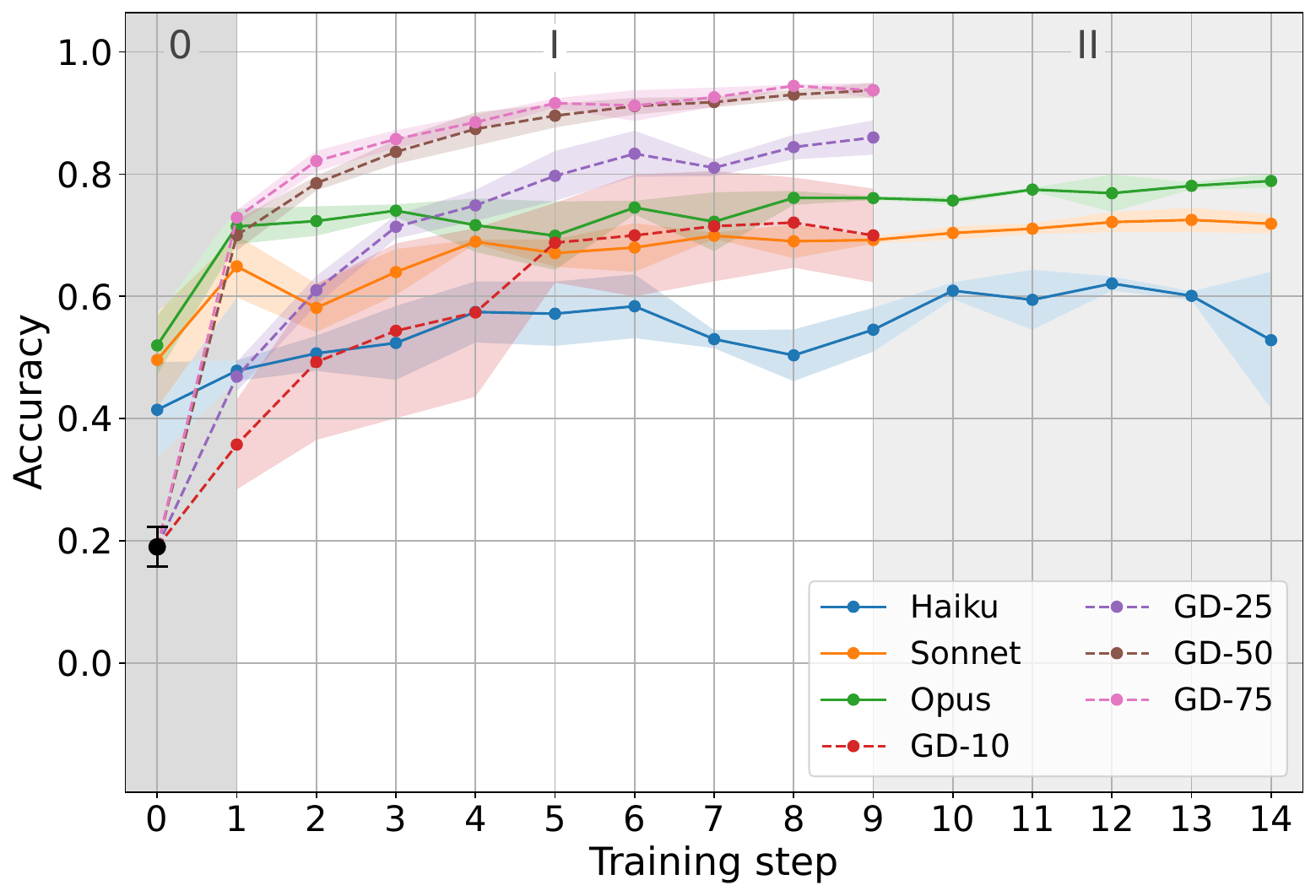}
    \caption{MotionSense}
  \end{subfigure}
  \begin{subfigure}[t]{0.49\textwidth}
    \centering
    \includegraphics[width=\textwidth]{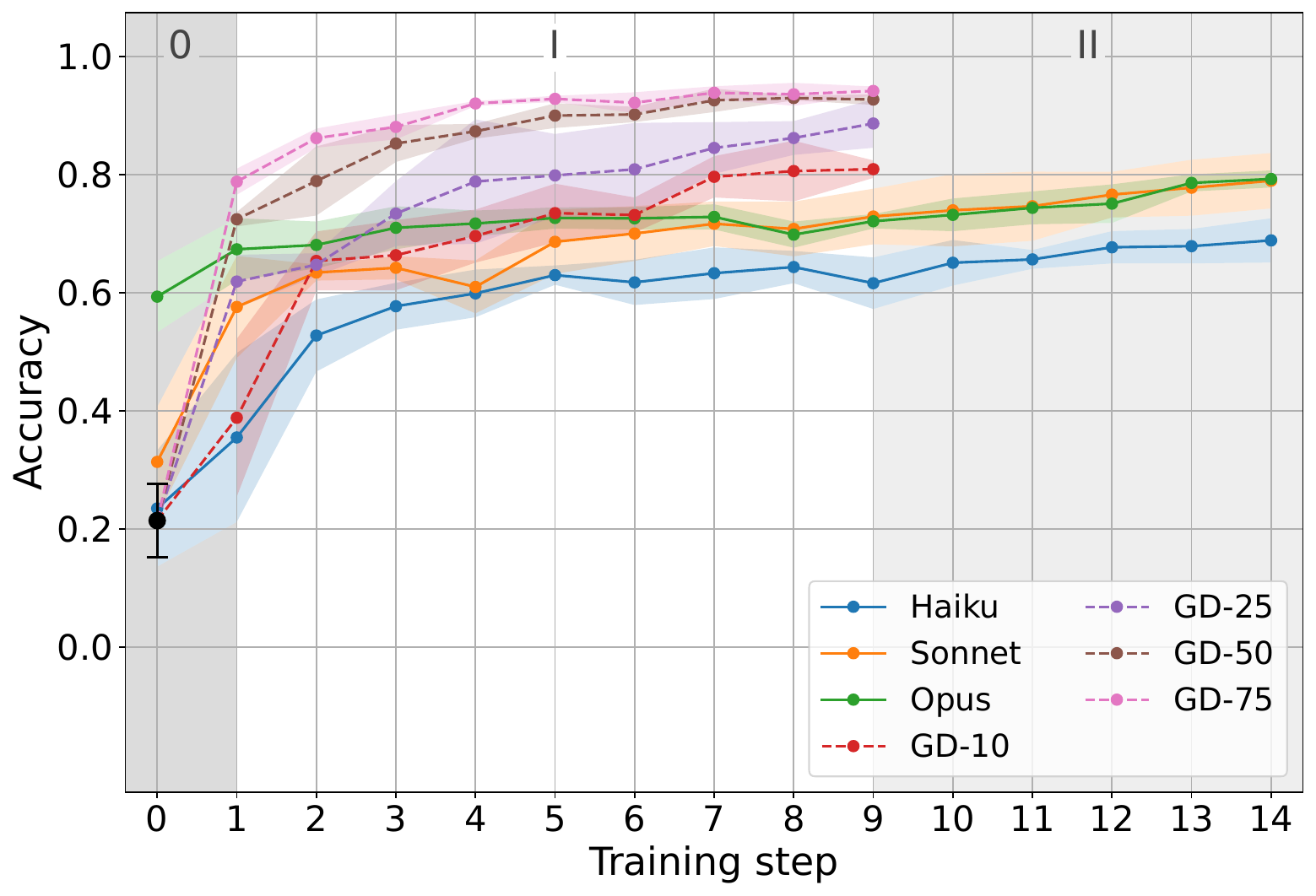}
    \caption{UCI-HAR}
  \end{subfigure}
  
  \centering
  \begin{subfigure}[t]{0.49\textwidth}
    \centering
    \includegraphics[width=\textwidth]{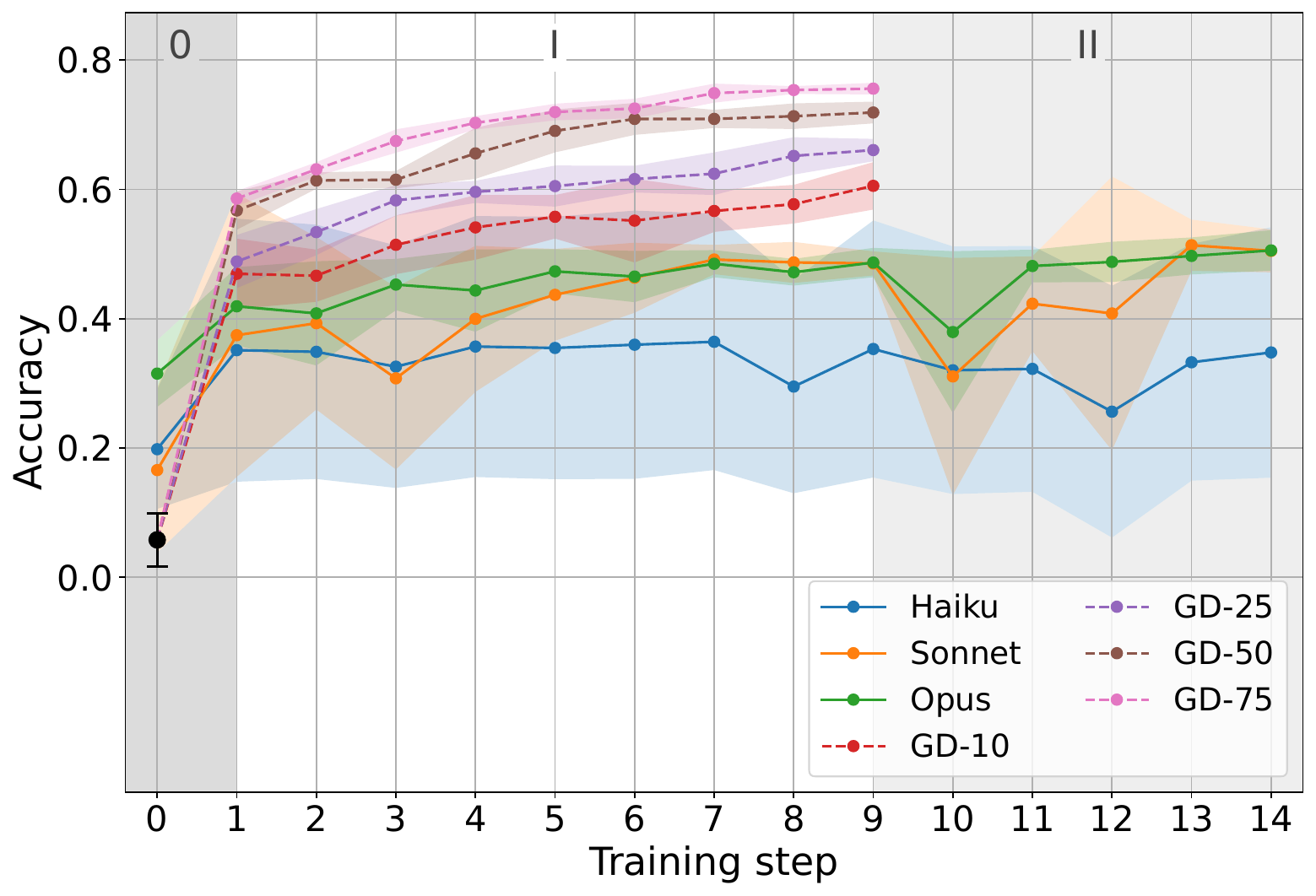}
    \caption{WatchHAR}
  \end{subfigure}
  \begin{subfigure}[t]{0.49\textwidth}
    \centering
    \includegraphics[width=\textwidth]{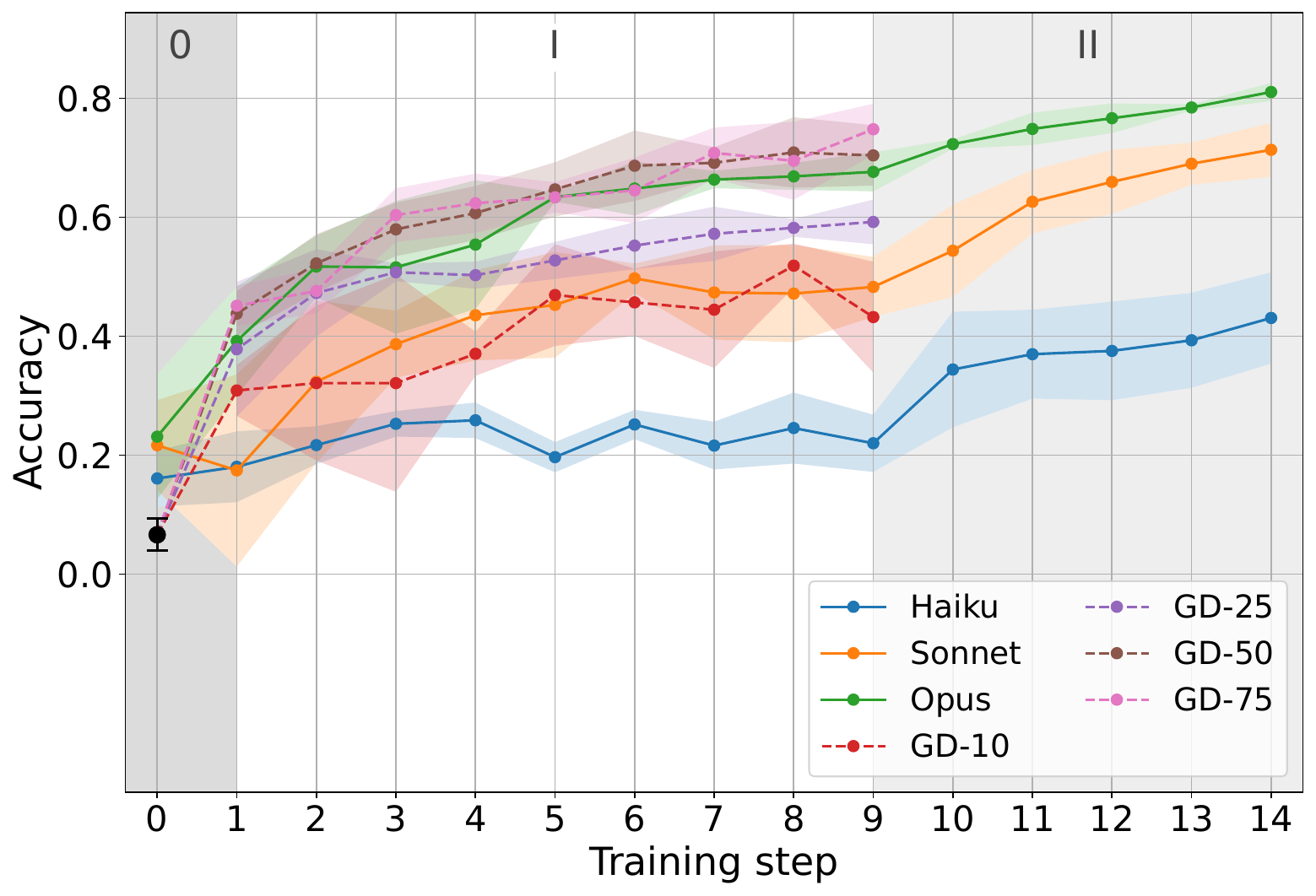}
    \caption{MHEALTH}
  \end{subfigure}
  
  \caption{Accuracy achieved by the three LLMs varying the number of iteration steps in the different phases, compared to gradient-based training on 10\% (GD-10), 25\% (GD-25), 50\% (GD-50) and 75\% (GD-75) of the training set.}
  \label{fig:results}
\end{figure*}

Figure \ref{fig:results} illustrates the evolution of classification accuracy across the three experimental phases.

A notable result can be seen in Phase 0, where the LLMs program the network weights without feedback or access to data. 
In this case, in fact, the LLM-programmed classifiers achieved an appreciably higher average accuracy than the randomly initialized network (black point in the plot).
Overall, Opus provides the best starting point, achieving an accuracy of 59\% on UCI-HAR and 52\% on MotionSense. On average, its initial accuracy is 41.5\%, compared to 29.8\% for Sonnet and 25.2\% for Haiku, evaluated on all four datasets.

These results are particularly interesting because they show that the LLMs are able to translate their prior knowledge of human movement and inertial sensing into numerical parameters within the given CNN architecture. 

During Phase~I, the introduction of aggregate performance feedback leads to substantial improvements. Despite having no direct access to sensor recordings, the LLMs are able to revise their weight assignments and improve classification performance.
Across the four datasets, mean accuracy increases to 43.4\%, 59.7\%, and 66.1\% for Haiku, Sonnet, and Opus, respectively. Most of the improvement occurs during the early iterations, suggesting that aggregate feedback can help the LLMs identify major weaknesses in their initial designs.

Classification accuracy fluctuates across weight-programming steps. Because only the most recent evaluation feedback is available to the LLM, its revisions to the classifier weights may reduce accuracy at the next step. The two approaches differ in how they determine weight updates. Gradient descent uses the gradient of an explicit loss function, whereas the LLM selects weight revisions by interpreting the available feedback.



Phase II produces different results depending on the dataset. On MHEALTH, fewer data points give all three LLMs an advantage. Opus increases its accuracy from 67\% to 81\%, while Sonnet gains approximately 23 percentage points. Haiku also gains, reaching approximately 43\% in the final iteration.


On MotionSense, the improvement obtained through labeled examples is more limited. Opus and Sonnet already achieve relatively high accuracy at the end of Phase~I, reaching 78.9\% and 72.3\%, respectively, at the final iteration. This suggests that several of the movement patterns associated with basic locomotion can already be represented reasonably well through prior knowledge and aggregate feedback.

A similar behavior is observed on UCI-HAR, where Opus and Sonnet progressively converge towards comparable final accuracies of 79.2\% and 78.9\%, respectively. The initial advantage of Opus becomes considerably smaller as additional information is introduced. This observation suggests that the availability of feedback may partially compensate for differences between LLMs.

In contrast, watchHAR remains the most challenging dataset for all three LLMs. Sonnet and Opus reach approximately 50\% accuracy, while Haiku remains below 35\%. Unlike basic locomotion activities, several activities in watchHAR involve subtle and potentially similar wrist movements. Distinguishing these activities may therefore require more detailed temporal representations than those that the LLMs are able to construct from general knowledge and feedback.

In conclusion, the introduction of labeled data does not necessarily yield immediate improvements. 
On watchHAR, both Sonnet and Opus exhibit a transient decrease in accuracy at the beginning of Phase~II, followed by a recovery in subsequent iterations. 
A possible explanation is that the additional information initially interferes with the reasoning process of the LLM, resulting in a temporary deterioration in performance. 
Moreover, the improvements observed during Phase~II cannot be attributed exclusively to the labeled examples, since further feedback and design iterations occur concurrently.

Opus achieved the highest accuracy on each of the four datasets, with an average of 72\%, followed by Sonnet (68\%) and Haiku (49\%). Overall, these results indicate that the ability to program neural network weights depends on both the underlying LLM and the complexity of the recognition task.



\subsection{Comparison with Gradient-Based Optimization}
\label{sec:gradient_comparison}

For reference, the CNN classifier was trained using conventional supervised gradient-based learning. In order to investigate the influence of the available data on the training, the results obtained with increasingly small partitions of the labelled dataset (10\%, 25\%, 50\%, and 75\%) were also reported (see Figure \ref{fig:results}).
In each plot, an iteration of the WSP process is aligned with a single epoch of gradient-based training, trying to make a comparison, although the two steps are not directly equivalent. 
In fact, during each training epoch, the conventional approach processes the entire available training set and updates the network weights through backpropagation after each batch. 
Conversely, WSP relies exclusively on aggregate performance feedback in Phase I. The subsequent Phase II, which was carried out only for the WSP approach, provides the LLM with a maximum of 16 labeled windows per class to reconsider previous weight assignments.

This comparison allows us to examine how closely WSP can approach conventional training performance without attempting to establish a direct comparison, which, given the specific characteristics of the WSP procedure, would not otherwise be possible.

Despite the promising results achieved through direct weight programming, conventional supervised training yields higher final classification accuracy across all four datasets, even when considering the smallest supervised data budget (GD-10).

Opus on MHEALTH yields an accuracy result closest to that obtained with conventional training, about 81\%, compared to 82\% when the model is trained on only 10\% of the data.
For the MotionSense and UCI-HAR datasets, the WSP approach suffers a loss of approximately 15 percentage points, while the largest gap is observed on the watchHAR dataset, where classical gradient descent training achieves an accuracy of 69\%, compared to 50\% for Opus.

These results reveal a fundamental difference between the two approaches. LLMs can leverage prior knowledge to build meaningful signal processing operations and classification rules directly within the network. However, determining effective numerical values for approximately 200K parameters remains a challenging task, especially when the relationships between sensor measurements and activity classes are complex.

Gradient-based training allows weights to be adjusted based on their contribution to the final goal, allowing the classifier network to uncover representations and decision boundaries that would be difficult to identify solely through a reasoning process.



Overall, these results demonstrate the potential of LLM-based weight programming without defining it as a replacement for conventional optimization. An LLM is able to modify the parameters of neural classifiers and achieve substantial classification accuracy without gradient-based weight adaptation. Nonetheless, supervised learning remains more effective in the analyzed experiments.

\subsection{Execution Time and Token Consumption}
\label{sec:resource_consumption}

\begin{table*}[h]
    \centering
    \caption{Execution time and total token usage by the LLMs throughout the WSP protocol. Overall represents the average of all runs in the experiment.}
    \label{tab:computational_cost}
    \begin{tabular}{llcccc}
        \toprule
        \textbf{Dataset} &
        \textbf{Model} &
        \textbf{Wall-clock time (min)} &
        \textbf{Input (M)} &
        \textbf{Output (M)} &
        \textbf{Total (M)} \\
        \midrule

        \multirow{3}{*}{MHEALTH}
        & Haiku
        & $40.2 \pm 4.5$
        & $26.24 \pm 6.14$
        & $0.422 \pm 0.050$
        & $26.66 \pm 6.19$ \\

        & Sonnet
        & $59.6 \pm 2.3$
        & $21.90 \pm 1.91$
        & $0.396 \pm 0.020$
        & $22.29 \pm 1.91$ \\

        & Opus
        & $55.6 \pm 5.7$
        & $15.74 \pm 0.55$
        & $0.286 \pm 0.021$
        & $16.03 \pm 0.54$ \\

        \midrule

        \multirow{3}{*}{MotionSense}
        & Haiku
        & $40.9 \pm 4.1$
        & $25.62 \pm 1.40$
        & $0.334 \pm 0.039$
        & $25.95 \pm 1.36$ \\

        & Sonnet
        & $54.3 \pm 9.7$
        & $15.57 \pm 2.67$
        & $0.296 \pm 0.027$
        & $15.87 \pm 2.65$ \\

        & Opus
        & $61.0 \pm 18.5$
        & $19.58 \pm 6.42$
        & $0.251 \pm 0.027$
        & $19.83 \pm 6.45$ \\

        \midrule

        \multirow{3}{*}{UCI-HAR}
        & Haiku
        & $37.1 \pm 7.6$
        & $24.33 \pm 6.50$
        & $0.369 \pm 0.057$
        & $24.70 \pm 6.52$ \\

        & Sonnet
        & $87.3 \pm 42.4$
        & $15.54 \pm 2.74$
        & $0.421 \pm 0.003$
        & $15.96 \pm 2.75$ \\

        & Opus
        & $53.2 \pm 13.7$
        & $17.47 \pm 5.82$
        & $0.249 \pm 0.049$
        & $17.72 \pm 5.86$ \\

        \midrule

        \multirow{3}{*}{watchHAR}
        & Haiku
        & $38.6 \pm 9.3$
        & $19.72 \pm 3.66$
        & $0.339 \pm 0.024$
        & $20.05 \pm 3.67$ \\

        & Sonnet
        & $53.5 \pm 8.4$
        & $15.79 \pm 1.24$
        & $0.331 \pm 0.056$
        & $16.12 \pm 1.28$ \\

        & Opus
        & $76.2 \pm 59.4$
        & $18.71 \pm 5.78$
        & $0.276 \pm 0.076$
        & $18.99 \pm 5.86$ \\

        \midrule

        \multirow{3}{*}{\textbf{Overall}}
        & Haiku
        & $\mathbf{39.2 \pm 5.9}$
        & $23.98 \pm 4.94$
        & $0.366 \pm 0.053$
        & $24.34 \pm 4.97$ \\

        & Sonnet
        & $61.5 \pm 19.6$
        & $\mathbf{17.35 \pm 3.43}$
        & $0.355 \pm 0.059$
        & $\mathbf{17.70 \pm 3.45}$ \\

        & Opus
        & $61.5 \pm 28.8$
        & $17.88 \pm 4.70$
        & $\mathbf{0.266 \pm 0.045}$
        & $18.14 \pm 4.73$ \\

        \bottomrule
    \end{tabular}
\end{table*}

Table~\ref{tab:computational_cost} summarizes the execution time and tokens associated with the proposed WSP protocol.
Beyond classification performance, these results provide a basis for assessing the practical convenience and environmental sustainability of employing LLM agents to determine neural network parameters instead of relying on conventional training.

In terms of execution time, Haiku is the fastest model, requiring approximately 39.2 minutes per experiment, compared to 61.5 minutes for both Sonnet and Opus. However, despite its shorter execution time, Haiku exhibits the highest overall token usage, averaging 24.34 million tokens per experiment, compared to 17.70 million for Sonnet and 18.14 million for Opus. These results indicate that employing a lighter LLM does not necessarily reduce the token requirements of the WSP process.

This difference is particularly evident when analyzing input token consumption, which accounts for approximately 98\% of the total token usage across all three models. Haiku requires an average of 23.98 million input tokens, compared to 17.35 million for Sonnet and 17.88 million for Opus, representing an increase of approximately 38.2\% and 34.1\%, respectively. This behavior is consistent with the iterative nature of the proposed framework, in which previous interactions, generated code, design decisions, and evaluation feedback accumulate throughout the experiment.
Moreover, the higher number of tokens consumed by the smallest LLM with respect to the larger may be due to the need of the former to increase the number of reasoning steps to complete the task.

A similar observation emerges from the analysis of output tokens. Opus generates approximately 265,500 output tokens per experiment, compared to 355,400 for Sonnet, and 366,200 for Haiku. 
This corresponds to a reduction of approximately 25.3\% and 27.5\%, respectively. 
These findings suggest that more capable LLMs can produce more effective weight assignments while making use of a lower number of reasoning steps. 
Consequently, a larger number of used tokens does not necessarily lead to better neural classifiers.


Execution time also varies considerably between runs, particularly for Sonnet on UCI-HAR and Opus on watchHAR, with standard deviations of 42.4 and 59.4 minutes, respectively. This variability may reflect differences in the complexity of the generated solutions, tool execution, and the allocation and availability of computational resources on Anthropic's infrastructure. 
Since these conditions are beyond our control, direct comparisons of execution times across different runs and LLMs should be interpreted with caution. The reported wall-clock times are useful to provide an indication of the time required by a researcher to apply the WSP approach.

The substantial token consumption observed in our experiments underlines important environmental and ethical considerations. Each WSP experiment requires between about 17 and 24 million tokens, approximately 98\% of which are input tokens.

The energy consumed per token varies considerably with model architecture, hardware, and inference configuration; it is estimated to range from 0.72 to 7.46~J under specific experimental conditions \cite{vellaisamy2026characterization}. 
Assuming these values are representative of the models employed in this work, the estimated energy cost per experiment ranges from approximately 12 to 180~MJ (i.e., about 3.3 to 50~kWh). The upper bound is of the same order of magnitude as the weekly electricity consumption of an average European household.
Moreover, the environmental impact of such intensive LLM usage extends beyond electricity consumption, involving freshwater consumption for data center cooling and electricity generation, as well as associated carbon emissions \cite{horswill2026greenpixie, sharma2026hidden}.

The traditional gradient-based training of the same classifier requires approximately 1s per epoch, for a total training time of about 100s for completing the 100 epochs of training.
Assuming an average power consumption of about 200~W for training on a common CPU, the corresponding energy expenditure is approximately 20~kJ (5,56~Wh), which is less than the energy required to make a cup of tea. 
Although a direct quantitative comparison of energy consumption is not possible without measurements of the remote inference infrastructure, these observations highlight the importance of considering resource requirements alongside classification performance.


Another factor affecting the practical convenience of WSP is the human effort required to establish experimental constraints, design effective prompts, prepare the execution environment, and verify the generated solutions. Although not explicitly quantified in this study, this additional effort should be considered alongside execution time and token consumption when evaluating WSP against established gradient-based training procedures.

\section{Conclusion}
\label{sec:conclusion}

In this work, an investigation of LLM-based WSP for sensor-based HAR has been conducted using four public datasets through the definition of a rigorous experimental protocol involving three subsequent phases, namely, knowledge-based programming, feedback-guided programming, and few-shot programming.
A comparison with traditional gradient-based training shows that LLMs can directly program the weights of a neural network classifier for HAR, achieving substantial classification performance. 
However, traditional training outperformed WSP on all datasets, even with 10\% of the training data. 
Moreover, each LLM experiment required 39-62 minutes and 17.7-24.3 million tokens, corresponding to an estimated 3.3-50~kWh, besides water use, emissions, and human effort. 
WSP thus shifts the cost of network construction from numerical optimization to LLM inference, making it hard to justify training from scratch when gradient-based alternatives exist. 

It is likely that a more suitable application of the LLM-based WSP can be found in personalizing a generic classifier to a new subject during the deployment phase. In fact, conventional fine-tuning requires the user to record several labeled samples, which may be impractical in some circumstances.
Instead, an LLM could adjust a small subset of the parameters of a pre-trained classifier based on the knowledge of the subject's characteristics, such as sex, age, height, and body mass. This direction, together with the evaluation of other LLM families, will be investigated in future work.

\section*{Acknowledgment}
During the preparation of this manuscript, the authors used OpenAI's ChatGPT-6.2 for the purposes of producing Figure \ref{fig:workflow} and Grammarly to correct typos. The authors have reviewed and edited the output and take full responsibility for the content of this publication.

\bibliographystyle{IEEEtran}
\bibliography{bibliography}

@misc{anthropic_claude_2026,
  author       = {{Anthropic}},
  title        = {{Claude} (Large Language Model)},
  year         = {2026},
  howpublished = {\url{https://claude.ai}},
  note         = {Last accessed: December 16, 2026}
}

@article{ordonez2016deep,
  title={Deep convolutional and lstm recurrent neural networks for multimodal wearable activity recognition},
  author={Ord{\'o}{\~n}ez, Francisco Javier and Roggen, Daniel},
  journal={sensors},
  volume={16},
  number={1},
  pages={115},
  year={2016},
  publisher={Multidisciplinary Digital Publishing Institute}
}

@article{bigelli2024privacy,
  title={Privacy preservation in sensor-based Human Activity Recognition through autoencoders for low-power IoT devices},
  author={Bigelli, Leonardo and Contoli, Chiara and Freschi, Valerio and Lattanzi, Emanuele},
  journal={Internet of things},
  volume={26},
  pages={101189},
  year={2024},
  publisher={Elsevier}
}

@article{lattanzi2026energy,
  title={Energy-Efficient Dense Classification of Inertial Signals for Continuous Human Activity Recognition on Wearable IoT Devices},
  author={Lattanzi, Emanuele and Bigelli, Leonardo and Freschi, Valerio and Kania, Nicholas},
  journal={IEEE Internet of Things Journal},
  year={2026},
  publisher={IEEE}
}

@inproceedings{ji2024hargpt,
  title={Hargpt: Are llms zero-shot human activity recognizers?},
  author={Ji, Sijie and Zheng, Xinzhe and Wu, Chenshu},
  booktitle={2024 IEEE International Workshop on Foundation Models for Cyber-Physical Systems \& Internet of Things (FMSys)},
  pages={38--43},
  year={2024},
  organization={IEEE}
}

@inproceedings{li2025sensorllm,
  title={Sensorllm: Aligning large language models with motion sensors for human activity recognition},
  author={Li, Zechen and Deldari, Shohreh and Chen, Linyao and Xue, Hao and Salim, Flora D},
  booktitle={Proceedings of the 2025 Conference on Empirical Methods in Natural Language Processing},
  pages={354--379},
  year={2025}
}

@misc{ha2016hypernetworks,
      title={HyperNetworks}, 
      author={David Ha and Andrew Dai and Quoc V. Le},
      year={2016},
      eprint={1609.09106},
      archivePrefix={arXiv},
      primaryClass={cs.LG},
      url={https://arxiv.org/abs/1609.09106}, 
}

@article{zhang2026sensorlm,
  title={SensorLM: Learning the language of wearable sensors},
  author={Zhang, Yuwei and Ayush, Kumar and Qiao, Siyuan and Heydari, A Ali and Narayanswamy, Girish and Xu, Max and Metwally, Ahmed and Xu, Jinhua and Garrison, Jake and Xu, Xuhai and others},
  journal={Advances in Neural Information Processing Systems},
  volume={38},
  pages={46813--46849},
  year={2026}
}

@misc{takehi2026sparks,
  author       = {Rikiya Takehi and Jayden Teoh and Alex Zhang and Omar Khattab},
  title        = {Sparks of Weight-Space Programming: {LLMs} Can Natively Read \& Write Neural Network Weights},
  year         = {2026},
  month        = nov,
  howpublished = {Blog post},
  url          = {https://rikiyat.github.io/blog/weight-space-programming/}
}

@article{varam2026mixed,
  title={Mixed Signals: Weight-Space Programming for EEG and ECG},
  author={Varam, Dara and Najafi, Taraneh Aminosharieh and Atienza, David},
  journal={arXiv preprint arXiv:2611.13758},
  year={2026}
}

@article{lindner2023tracr,
  title={Tracr: Compiled transformers as a laboratory for interpretability},
  author={Lindner, David and Kram{\'a}r, J{\'a}nos and Farquhar, Sebastian and Rahtz, Matthew and McGrath, Tom and Mikulik, Vladimir},
  journal={Advances in Neural Information Processing Systems},
  volume={36},
  pages={37876--37899},
  year={2023}
}

@article{wang2025neurogen,
  title={Neurogen: Neural network parameter generation via large language models},
  author={Wang, Jiaqi and Zhang, Yusen and Li, Xi},
  journal={arXiv preprint arXiv:2505.12470},
  year={2025}
}

@article{goworek2026replicating,
  title={Replicating and extending weight-space programming: Frontier LLMs compile programs into weights and read input layers},
  author={Goworek, Roksana and Hickey, Alexander and Nanni, Federico and O'Reilly, Martin},
  journal={arXiv preprint arXiv:2611.21449},
  year={2026}
}

@article{lindholz2026weight,
  title={Weight-Space Programming for Medical Imaging: Do We Still Need Training Data?},
  author={Lindholz, Maximilian and Ruppel, Richard and Milnik, Annette and Halskov, Sebastian and Eminovic, Semil and Hamm, Charlie A and Schmidt, Robin and Knupfer, Anika and Hutter, Jana and M{\"u}ller, Johanna P and others},
  journal={arXiv preprint arXiv:2611.12066},
  year={2026}
}

@article{oksanen2026weight,
  title={Weight-space programming for tractor guidance controller: large language models natively write neural network weights that steer a real tractor},
  author={Oksanen, Timo},
  journal={arXiv preprint arXiv:2611.21958},
  year={2026}
}

@article{marasini2026weightbench,
  title={WeightBench: Evaluating language models as weight-space programmers},
  author={Marasini, Aayush and Khadka, Barsat and Rahimi, Nick},
  journal={arXiv preprint arXiv:2611.18553},
  year={2026}
}

@article{yuan2026biowsp,
  title={BioWSP: LLM Agents are Strong Weight-space Programmers for Diverse Biomedical ML Tasks},
  author={Yuan, Yucheng and Cao, Shuying and Wu, Fang and Shen, Shuaike and Zhang, Jiayuan and Zhang, Junhao and Cao, Ruoan and Pang, Yuanbo and Li, Xiaomin and Wang, Yucheng and others},
  journal={arXiv preprint arXiv:2612.10537},
  year={2026}
}

@inproceedings{malekzadeh2019mobile,
  title={Mobile sensor data anonymization},
  author={Malekzadeh, Mohammad and Clegg, Richard G and Cavallaro, Andrea and Haddadi, Hamed},
  booktitle={Proceedings of the international conference on internet of things design and implementation},
  pages={49--58},
  year={2019}
}

@misc{banos2014mhealth,
  author       = {Banos, Oresti and Garcia, Rafael and Saez, Alejandro},
  title        = {{MHEALTH}},
  year         = {2014},
  howpublished = {UCI Machine Learning Repository},
  note         = {{DOI}: https://doi.org/10.24432/C5TW22}
}

@misc{ucihar2013,
  author       = {Reyes-Ortiz, Jorge and Anguita, Davide and Ghio, Alessandro and Oneto, Luca and Parra, Xavier},
  title        = {{Human Activity Recognition Using Smartphones}},
  year         = {2013},
  howpublished = {UCI Machine Learning Repository},
  note         = {{DOI}: https://doi.org/10.24432/C54S4K}
}

@dataset{watchhar2022,
  author       = {Ada Alevizaki and
                  Niki Trigoni},
  title        = {watchHAR: A Smartwatch IMU dataset for Activities
                   of Daily Living
                  },
  month        = sep,
  year         = 2022,
  publisher    = {Zenodo},
  doi          = {10.5281/zenodo.7092553},
  url          = {https://doi.org/10.5281/zenodo.7092553},
}

@inproceedings{vellaisamy2026characterization,
  title={Characterization of request and token energy costs for LLM inference workloads on GPU platforms},
  author={Vellaisamy, Prabhu and Lam, Vanessa and Blanton, Shawn and Shen, John Paul},
  booktitle={2026 IEEE International Symposium on Workload Characterization (IISWC)},
  pages={188--200},
  year={2026},
  organization={IEEE}
}

@article{horswill2026greenpixie,
  title={Greenpixie's AI Token Methodology: Assessing the Energy, Water and CO2-eq Impact of AI Tokens for Open and Closed Weight Models},
  author={Horswill, Joshua and Hunter, Ross and Clifford, Matt and Hall, James},
  journal={arXiv preprint arXiv:2609.33965},
  year={2026}
}

@article{sharma2026hidden,
  title={The Hidden Thirst of AI: A Framework for Estimating Direct, Indirect, and Scarcity-Adjusted Freshwater Consumption per LLM Query},
  author={Sharma, Bhanu and Tiwari, Amit and Kaur, Rashanjot and Park, Kathleen Marshall and Pinsky, Eugene},
  journal={Green},
  volume={1},
  number={2},
  pages={8},
  year={2026},
  publisher={MDPI}
}

\end{document}